\documentclass[letterpaper]{article}
\usepackage{aaai2027}
\usepackage[hyphens]{url}
\usepackage{graphicx}
\usepackage{natbib}
\usepackage{caption}
\usepackage{booktabs}
\usepackage{multirow}
\usepackage{makecell}
\usepackage{array}

\usepackage{amsmath}
\usepackage{amssymb}

\usepackage{pifont}
\newcommand{\cmark}{\ding{51}}
\newcommand{\xmark}{\ding{55}}

\title{Separate Changes from Differences: Common-Feature Learning 
for Multimodal Remote Sensing Change Detection}

\author{
    Kan Wei\textsuperscript{\rm 1,2,3,4}\thanks{Equal contribution.},
    Jiahui Cui\textsuperscript{\rm 1,2,3,4*},
    Enze Zhu\textsuperscript{\rm 1,2,3,4},
    Yichang Luo\textsuperscript{\rm 1,2,3,4},\\
    Haoran Zhou\textsuperscript{\rm 1,2,3,4}\thanks{Corresponding authors.},
    Lei Wang\textsuperscript{\rm 1,2,3,4},
    Xinyu Zhao\textsuperscript{\rm 1,2,3,4},
    Gemine Vivone\textsuperscript{\rm 5},
    Jing Yao\textsuperscript{\rm 1,6$\dagger$}
}

\affiliations{
    \textsuperscript{\rm 1}
    Aerospace Information Research Institute (AIR), Chinese Academy of Sciences (CAS), Beijing, China\\
    \textsuperscript{\rm 2}
    Key Laboratory of Target Cognition and Application Technology (TCAT), Beijing, China\\
    \textsuperscript{\rm 3}
    University of Chinese Academy of Sciences (UCAS), Beijing, China\\
    \textsuperscript{\rm 4}
    School of Electronic, Electrical and Communication Engineering,
    UCAS, Beijing, China\\
    \textsuperscript{\rm 5}
    Institute of Methodologies for Environmental Analysis, National Research Council (CNR-IMAA), Tito, Italy\\
    \textsuperscript{\rm 6} State Key Laboratory of  Remote Sensing and Digital Earth, AIR, CAS
}

\begin{document}
\maketitle

\begin{abstract}

Multimodal change detection is essential for Earth observation yet remains challenging due to pervasive spatial misregistration and domain discrepancies. 
Existing approaches either address these issues in isolation or struggle to exploit Vision Foundation Models (VFMs) under severe cross-sensor domain shifts. 
We propose CoReFlow, a unified framework that bridges cross-sensor gaps by coupling common-feature representation learning (CFRL) with bidirectional flow matching.
In CoReFlow, a generative reconstruction paradigm with dual modality-specific decoders and a re-encoding consistency loop drives a frozen VFM to distill modality-invariant features during training, while all generative components are discarded at inference, therefore incurring zero additional cost.
Furthermore, a mutual flow matching (MFM) module performs symmetric spatial alignment to eliminate single-anchor bias, while a parameter-free similarity-guided token exchange (SGTE) mechanism suppresses pseudo-variations.
Experiments on benchmarks covering binary change detection, semantic change detection, and building damage assessment demonstrate that CoReFlow achieves leading performance and strongest resilience to misregistration with a compact parameter footprint and low memory consumption. 
\end{abstract}

\begin{links}
    \link{Code}{https://github.com/Weikan0425/CoReFlow}
\end{links}

% =========================================================

\section{Introduction}
\label{sec:intro}
Remote sensing Change Detection (CD) is a fundamental task in Earth observation, enabling a wide range of applications including rapid disaster assessment~\cite{han2025multi, wei2026beyond}, urban expansion analysis~\cite{li2025dynamicearth,ahn2025generalizable}, and environmental monitoring~\cite{zheng2023scalable,benidir2025change}. Most existing CD approaches rely on homogeneous multitemporal imagery, implicitly assuming spectral and structural consistency across acquisitions captured by the same sensor. In practice, however, such consistent observations are often difficult to obtain in time-critical settings due to limited satellite revisit frequency and adverse atmospheric conditions~\cite{wei2024mgfnet}. Consequently, Multimodal Change Detection (MCD) that integrates heterogeneous sources such as optical imagery and Synthetic Aperture Radar (SAR) has attracted increasing attention, as it offers greater flexibility and enables all-weather monitoring. Nevertheless, the substantial domain discrepancies between different sensing modalities remain a major obstacle, making efficient feature alignment and reliable change identification particularly challenging~\cite{dong2024changeclip}.

\begin{figure}[t]
  \centering
  \includegraphics[width=\linewidth]{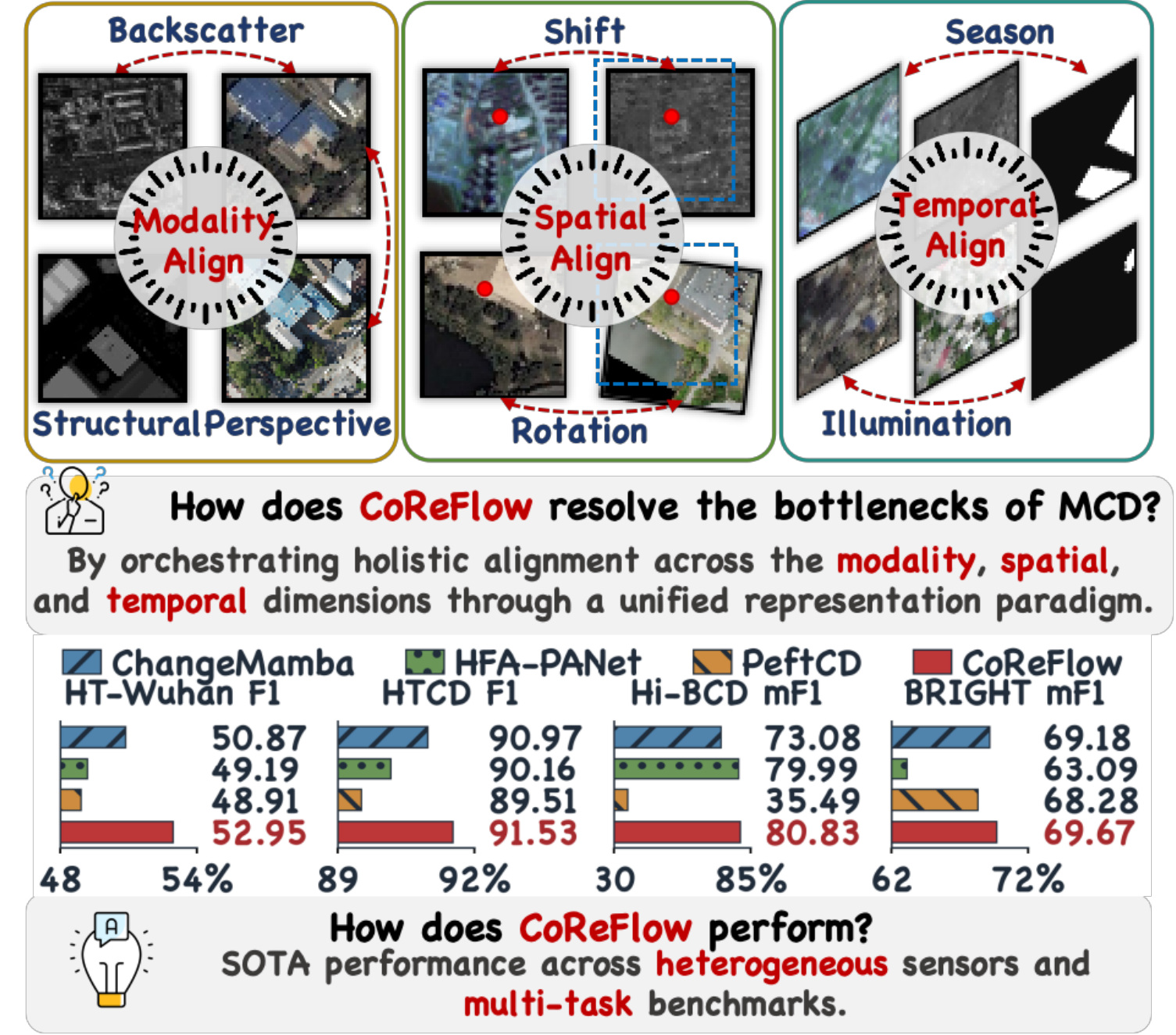}
  \caption{\textbf{CoReFlow} aligns modalities, space, and time and achieves superior performance over representative methods across four heterogeneous benchmarks. MCD denotes multimodal change detection.}
  \label{fig:1}
\end{figure}

\begin{figure}[t]
  \centering
  \includegraphics[width=\linewidth]{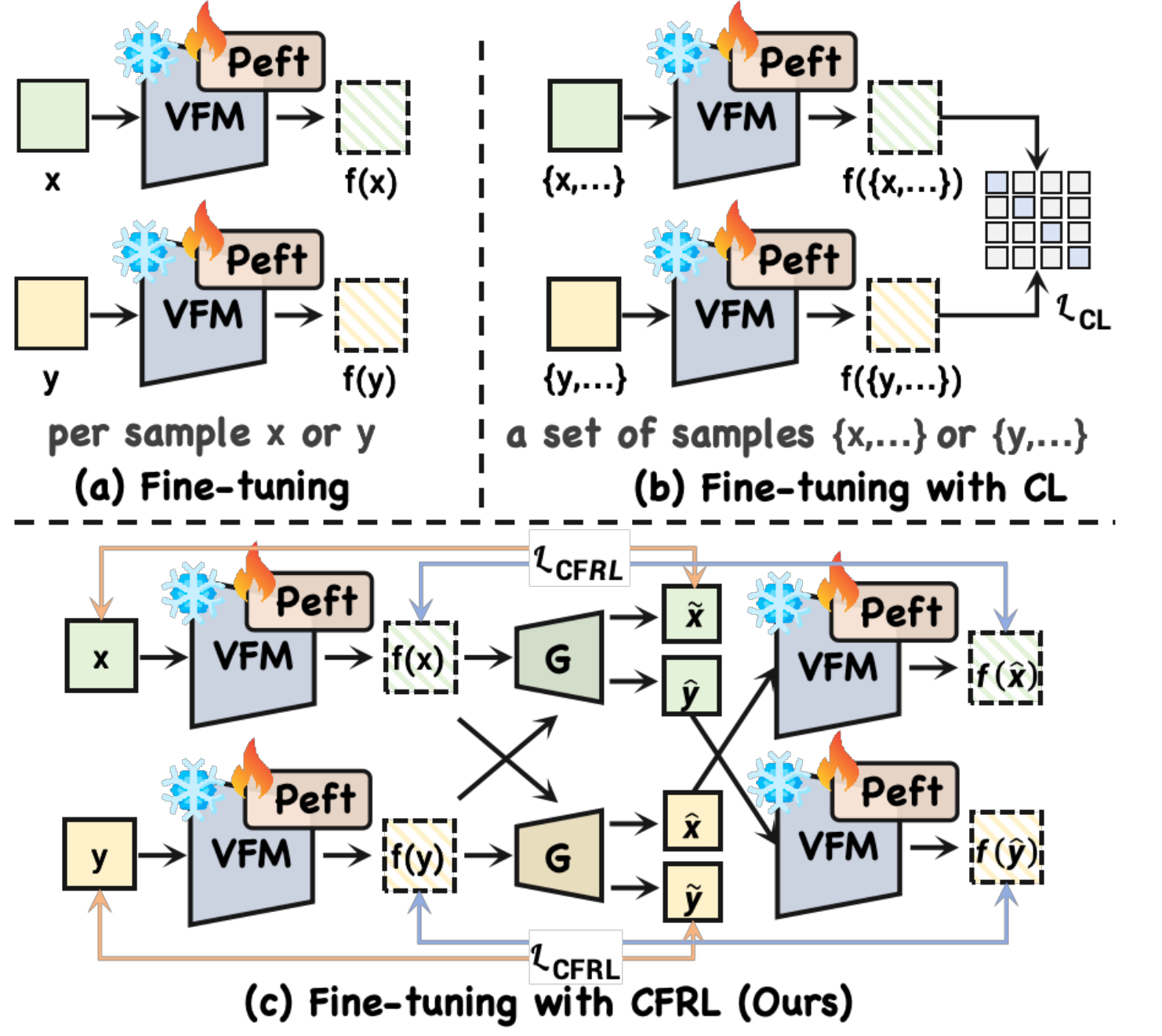}
  \caption{Fine-tuning with (a) per-sample PEFT, (b) batch-wise contrastive learning, and (c) CFRL with image generators. Flame: trainable; snowflake: frozen.}
  \label{fig:2}
\end{figure}

The integration of heterogeneous sources introduces several relevant challenges that hinder the efficacy of conventional CD frameworks. A primary challenge is the modality gap induced by distinct imaging physics, exemplified by SAR backscatter and optical spectral reflectance~\cite{zang2025feature,zhao2026first,chen2026multimodal}. These discrepancies are further exacerbated by the structural differences between optical imagery and Digital Surface Models (DSM), as well as the perspective and resolution variations inherent in satellite-to-drone comparisons. Beyond feature-level heterogeneity, the inherent difficulty in identifying reliable cross-modal tie points frequently leads to spatial misregistration, which necessitates the development of algorithms resilient to alignment offsets encountered in real-world applications~\cite{li2025deep}. Furthermore, although Vision Foundation Models (VFMs) provide strong representation capabilities, their transfer to MCD remains limited by the substantial domain shift between heterogeneous remote sensing modalities and the natural images used for pretraining~\cite{do2025robsense,jiang2025adaptvfms}. Consequently, tailoring VFMs to effectively bridge these modal gaps remains an underexplored avenue with substantial potential for enhancing CD performance in complex multimodal scenarios~\cite{ding2025s2c}.

To address the aforementioned challenges, recent literature has witnessed the emergence of specialized MCD frameworks where cross-modal feature alignment and common-feature representation are established as the dominant paradigms~\cite{TIP2025CFRL}. Regarding spatial inconsistencies, conventional strategies often adopt a sequential pipeline of registration followed by detection, while recent advancements incorporate data augmentation schemes involving misaligned degradation to enhance model robustness~\cite{guo2025flowmamba}. In this context, optical flow estimation has emerged as a promising mechanism to compensate for local geometric distortions between disparate sensors. Simultaneously, although fine-tuning VFMs has yielded significant performance gains in CD and multimodal fusion tasks for unified segmentation, such as the methodologies seen in MFNet~\cite{ma2025unified}, its application to the specific nuances of MCD remains inadequately investigated. This research gap necessitates a more sophisticated approach that can simultaneously navigate complex modality discrepancies and registration errors while fully harnessing the representational power of foundation models.

In response to the aforementioned limitations, we propose CoReFlow, a novel framework that couples Common-Feature Representation Learning (CFRL) and flow matching to bridge the gap between heterogeneous observations. Specifically, CoReFlow leverages a patch-based token exchange mechanism driven by cross-modal similarity metrics to achieve feature-level alignment between disparate sensors. To mitigate the adverse effects of spatial misalignment, a flow-based matching algorithm is integrated within the latent feature space to dynamically compensate for geometric offsets. Furthermore, we introduce a cross-style representation learning strategy to fine-tune VFMs into a unified common space, thereby optimizing their capability to extract domain-invariant features from multimodal data. The primary contributions of this work are summarized as follows:
\begin{itemize}
    \item We propose CoReFlow, a unified MCD framework that bridges heterogeneous domain gaps through generative common-feature learning. By coupling dual-decoder reconstruction with a re-encoding consistency loop, CoReFlow learns modality-invariant features from frozen VFMs during training while retaining a lightweight inference pipeline.
    \item We develop a dual-alignment strategy combining bidirectional mutual flow matching for symmetric spatial rectification with parameter-free similarity-guided token exchange for pseudo-variation suppression, jointly addressing geometric and spectral inconsistencies.
    \item Experiments on four benchmarks covering binary, semantic, and damage-level change detection show that CoReFlow achieves state-of-the-art accuracy with only $5.89$M trainable parameters, the lowest inference memory among VFM-based methods, and strong resilience to spatial misregistration.
\end{itemize}

\begin{figure*}[t]
  \centering
  \includegraphics[width=\linewidth]{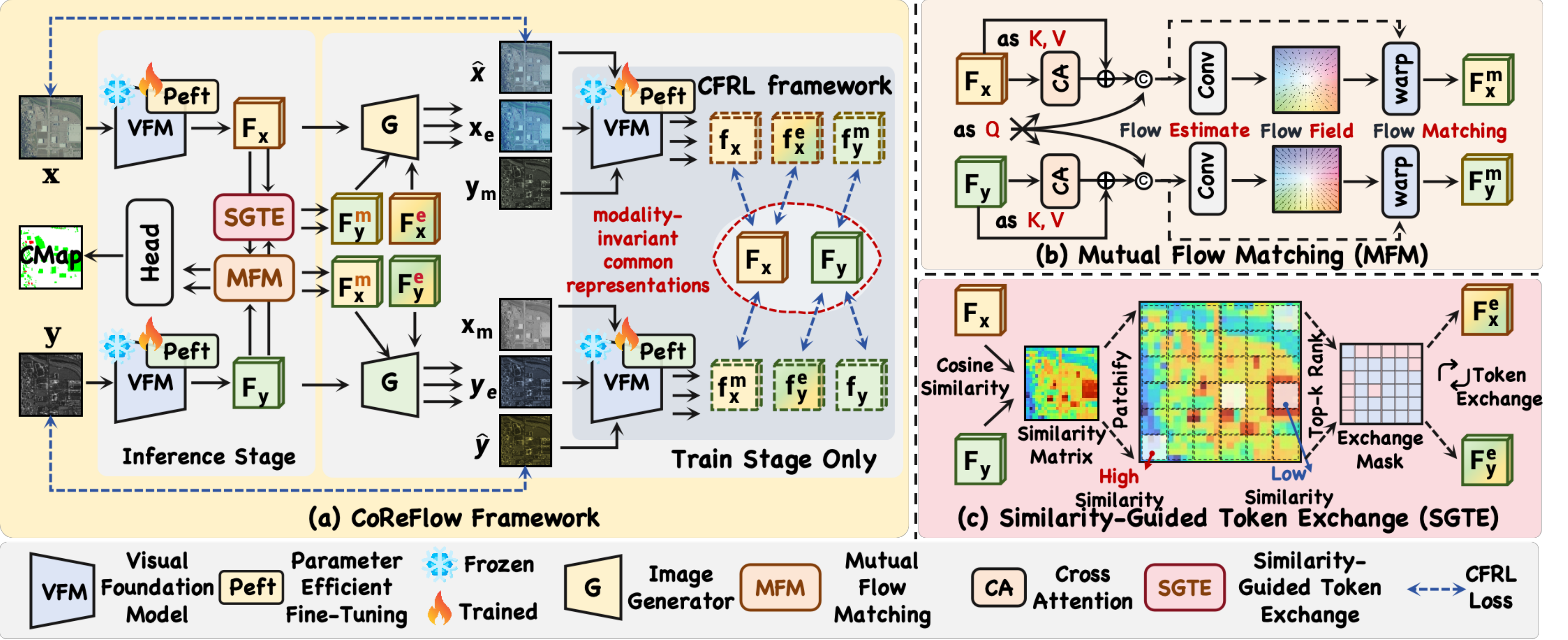}
  \caption{CoReFlow: (a) overall pipeline with a visual foundation model (VFM), parameter-efficient fine-tuning (PEFT), and image generators (G); (b) mutual flow matching with cross-attention (CA); (c) similarity-guided token exchange. Flame: trainable; snowflake: frozen.}
  \label{fig:3}
\end{figure*}

% =========================================================
\section{Related Work}

\noindent\textbf{Fine-tuning VFMs for Remote Sensing Change Detection.}
CD has long been studied with task-specific architectures, ranging from convolutional networks to transformer- and state-space-based models~\cite{chen2021remote,chen2024multi,zhang2025cdmamba}. Recently, VFMs have attracted increasing attention for their strong spatial and semantic priors, shifting CD from fully supervised architecture design toward efficient adaptation of pre-trained representations.

A representative direction is parameter-efficient fine-tuning (PEFT)\allowbreak~\cite{ding2023parameter,lin2025robust} for adapting models such as the Segment Anything Model (SAM)~\cite{kirillov2023segment} and DINO~\cite{simeoni2025dinov3}. SAM-CD~\cite{ding2024adapting}, EFI-SAM~\cite{huang2025sam}, and SAM2-CD~\cite{0SAM2} insert lightweight adapters into frozen encoders to enhance boundary awareness and temporal consistency. ChangeDino~\cite{cheng2025changedino} and PeftCD~\cite{dong2025peftcd} further employ LoRA or adapter modules on DINO-based backbones for discriminative feature extraction, as illustrated in Fig.~\ref{fig:2}(a). Despite their efficiency on homogeneous data, these generic adaptation strategies are less effective for MCD, where heterogeneous sensors introduce substantial domain gaps.

Contrastive learning has also been explored to improve multitemporal consistency in CD~\cite{chen2103self,mall2023change}, as shown in Fig.~\ref{fig:2}(b). Methods such as S2C~\cite{ding2025s2c} impose contrastive objectives during fine-tuning to learn invariant representations across temporal observations. However, such discriminative objectives typically rely on positive and negative pairs drawn from similar domains, making them less suited to the severe modality discrepancies encountered in MCD. While \citep{TIP2025CFRL} employ reconstruction and
re-encoding for unsupervised common-feature learning, our CFRL serves as a training-time VFM regularizer for supervised MCD, jointly exploiting self-reconstructed, spatially aligned, and token-exchanged proxies to learn modality-invariant yet change-discriminative representations (Fig.~\ref{fig:2}(c)).

\noindent\textbf{Feature Alignment for Mitigating Modality Discrepancies.}
Robust CD requires addressing temporal, modal, and spatial discrepancies. \textbf{Temporal alignment} aims to maintain consistency across multitemporal acquisitions~\cite{bernhard2023mapformer,zheng2024segment,zhao2025bi}. For instance, ChangeMamba~\cite{chen2024changemamba} adopts state-space models to capture long-range temporal dependencies. \textbf{Modal alignment} is crucial for MCD, where heterogeneous sensors cause substantial distribution shifts~\cite{zhang2022domain,he2023cross}. HFA-PANet~\cite{liu2025hierarchical} mitigates this issue through hierarchical feature alignment, while other methods rely on latent projection or image translation to construct comparable representations. \textbf{Spatial alignment} addresses misregistration caused by viewpoint and imaging differences. Recent methods such as URCNet~\cite{zhou2023unified} and FlowMamba~\cite{guo2025flowmamba} integrate registration with change detection, while optical flow has been employed for fine-grained feature warping.

Unlike conventional flow-based registration, our MFM performs task-driven bidirectional latent alignment without requiring inverse-consistent flows. By retaining both raw and aligned feature differences, CoReFlow jointly mitigates modality discrepancies and spatial misalignment while preserving genuine change evidence.

% \begin{algorithm}[t]
% \caption{CFRL: align, exchange, reconstruct, regularize}
% \label{alg:cfrl}
% \begin{algorithmic}[1]
% \Require latent features $\mathbf{F}_x, \mathbf{F}_y$; encoders $\Phi_x, \Phi_y$; generators $G_x, G_y$
% \Ensure CFRL objective loss $\mathcal{L}_{\mathrm{CFRL}}$
% \State $\{\mathbf{F}_{y\rightarrow x}^{m}, \mathbf{F}_{x\rightarrow y}^{m}\} \gets \textsc{Mfm}(\mathbf{F}_x, \mathbf{F}_y)$ \hfill \textit{bidirectional spatial alignment}
% \State $\{\mathbf{F}_x^e, \mathbf{F}_y^e\} \gets \textsc{Sgte}(\mathbf{F}_x, \mathbf{F}_y)$ \hfill \textit{semantic-preserving exchange}
% \State $\mathcal{R}_x \gets \{G_x(\mathbf{F}_x),\; G_x(\mathbf{F}_x^e),\; G_x(\mathbf{F}_{y\rightarrow x}^{m})\}$ \hfill \textit{reconstruct domain $x$ proxies}
% \State $\mathcal{R}_y \gets \{G_y(\mathbf{F}_y),\; G_y(\mathbf{F}_y^e),\; G_y(\mathbf{F}_{x\rightarrow y}^{m})\}$ \hfill \textit{reconstruct domain $y$ proxies}
% \State $\mathcal{L}_{\mathrm{CFRL}} \gets 0$
% \For{$a \in \{x, y\}$}
%     \For{$\bar{\mathbf{a}} \in \mathcal{R}_a$}
%         \State $\mathcal{L}_{\mathrm{CFRL}} \gets \mathcal{L}_{\mathrm{CFRL}} + \mathcal{D}(\bar{\mathbf{a}}, \mathbf{a}) + \|\Phi_a(\bar{\mathbf{a}}) - \mathbf{F}_a\|_2^2$ \hfill \textit{fidelity \& consistency}
%     \EndFor
% \EndFor
% \State \Return $\mathcal{L}_{\mathrm{CFRL}}$
% \end{algorithmic}
% \end{algorithm}

\section{Method}
\label{sec:method}

\subsection{CoReFlow Paradigm}
\label{sec:coreflow_paradigm}

In MCD, feature discrepancies arise from both genuine land-cover changes and nuisance modality gaps. While standard PEFT adapts VFMs to downstream tasks, it does not explicitly decouple sensor-induced variations from semantic change signals, making direct feature comparison prone to pseudo-changes. To address this issue, we propose \textbf{CoReFlow}, as shown in Fig.~\ref{fig:3}, a Common-Feature Representation Learning paradigm that encourages VFMs to extract modality-invariant semantics while preserving complementary sensor cues for change discrimination.

Let $\mathbf{x}, \mathbf{y} \in \mathbb{R}^{3 \times H \times W}$ denote a pair of heterogeneous images acquired at times $t_1$ and $t_2$, respectively. Single-channel inputs such as SAR or DSM are replicated into three channels. We instantiate a VFM encoder $\Phi(\cdot;\Theta)$ as the shared Siamese backbone, with frozen base weights $\Theta$ and modality-specific PEFT adapters parameterized by $\theta_x$ and $\theta_y$. Lightweight projection heads $\psi_x$ and $\psi_y$ embed the representations into a shared latent space:
\begin{equation}
    \mathbf{F}_x = \psi_x\big(\Phi(\mathbf{x}; \Theta, \theta_x)\big), 
    \quad 
    \mathbf{F}_y = \psi_y\big(\Phi(\mathbf{y}; \Theta, \theta_y)\big),
\end{equation}
where $\mathbf{F}_x, \mathbf{F}_y \in \mathbb{R}^{d \times h \times w}$. 

The core engine of CoReFlow is CFRL, which constructs reconstruction proxies from three sources: intrinsic self-features, spatially aligned cross-modal features via Mutual Flow Matching (MFM), and similarity-exchanged features via Similarity-Guided Token Exchange (SGTE). These proxies suppress misregistration noise and regularize common-feature learning, yielding a robust and efficient pipeline.

\subsection{Common-Feature Representation Learning}
\label{sec:cfrl}

As our primary architectural innovation, CFRL regularizes the VFM encoder through a closed reconstruction--re-encoding loop, as illustrated in Fig.~\ref{fig:3}(a). Instead of enforcing rigid pixel-level alignment across heterogeneous images, CFRL uses modality-specific generators to absorb sensor-dependent rendering factors, encouraging the encoder to learn modality-invariant yet change-discriminative representations.

Formally, we instantiate two lightweight generators with independent parameters, $G_x$ and $G_y$, to preserve modality-specific priors. Each generator is a compact decoder with sequential $3\times3$ Conv-BN-ReLU blocks interleaved with bilinear upsampling layers. Building upon the original features ($\mathbf{F}_x, \mathbf{F}_y$), SGTE-exchanged features ($\mathbf{F}_x^e, \mathbf{F}_y^e$), and MFM-aligned features ($\mathbf{F}_{y\rightarrow x}^{m}, \mathbf{F}_{x\rightarrow y}^{m}$), CFRL constructs a triad of reconstruction proxies:
\begin{equation}
\begin{aligned}
\mathcal{R}_x = \{&
\hat{\mathbf{x}}=G_x(\mathbf{F}_x),\;
\mathbf{x}_e=G_x(\mathbf{F}_x^e), \\
&
\mathbf{x}_m=G_x(\mathbf{F}_{y\rightarrow x}^{m})
\}, \\
\mathcal{R}_y = \{&
\hat{\mathbf{y}}=G_y(\mathbf{F}_y),\;
\mathbf{y}_e=G_y(\mathbf{F}_y^e), \\
&
\mathbf{y}_m=G_y(\mathbf{F}_{x\rightarrow y}^{m})
\}.
\end{aligned}
\end{equation}
Self-reconstruction stabilizes domain adaptation, SGTE introduces semantic-preserving modality perturbations, and MFM provides spatially aligned cross-modal references. Since these proxies share the semantics of the original observations but vary in appearance or spatial configuration, they discourage the encoder from exploiting sensor-specific shortcuts.

Let $\Phi_x(\cdot)$ and $\Phi_y(\cdot)$ denote the PEFT-adapted VFM branches from Eq.~(1). CFRL imposes image-level structural fidelity and feature-level representation consistency across all generated proxies:
\begin{equation}
\begin{aligned}
\mathcal{L}_{\mathrm{CFRL}}
=&
\sum_{\hat{\mathbf{x}}\in\mathcal{R}_x}
\left[
\mathcal{D}(\hat{\mathbf{x}}, \mathbf{x})
+
\left\|
\Phi_x(\hat{\mathbf{x}})-\operatorname{sg}(\mathbf{F}_x)
\right\|_2^2
\right] \\
&+
\sum_{\hat{\mathbf{y}}\in\mathcal{R}_y}
\left[
\mathcal{D}(\bar{\mathbf{y}}, \mathbf{y})
+
\left\|
\Phi_y(\hat{\mathbf{y}})-\operatorname{sg}(\mathbf{F}_y)
\right\|_2^2
\right],
\end{aligned}
\end{equation}
where $\operatorname{sg}(\cdot)$ denotes stop-gradient on the original latent features, which stabilizes the consistency target during proxy re-encoding. $\mathcal{D}(\cdot,\cdot)$ is a composite MSE and SSIM loss. The image-level term preserves target-domain validity, while the feature-level term pulls re-encoded proxies back to the original latent space, promoting common-feature learning without sacrificing change discriminability.

\subsection{Mutual Flow Matching}
\label{sec:mfm}

Spatial misregistration biases feature comparison toward offsets rather than true semantic changes. This issue is severe in MCD, where cross-sensor observations often exhibit local and non-rigid geometric deviations. Since image-space registration is easily disturbed by modality-specific appearance gaps, we introduce MFM, as shown in Fig.~\ref{fig:3}(b), to estimate reciprocal latent displacement fields and construct bidirectionally aligned cross-modal proxies.

First, MFM establishes cross-modal correspondence priors via bidirectional cross-attention:
\begin{equation}
\begin{aligned}
\mathbf{C}_{b\rightarrow a}
=
\mathrm{Softmax}
\left(
\frac{\mathbf{Q}_a\mathbf{K}_b^\top}{\sqrt{d}}
\right)\mathbf{V}_b,
\\
(a,b)\in\{(x,y),(y,x)\},
\end{aligned}
\end{equation}
where $a$ denotes the target coordinate system, $b$ denotes the source modality, $\mathbf{Q}_a$, $\mathbf{K}_b$, and $\mathbf{V}_b$ are projected from patch-pooled features. Specifically, $\mathbf{Q}_a$ is generated from target tokens, while $\mathbf{K}_b$ and $\mathbf{V}_b$ are obtained from source tokens through $1\times1$ convolutions, providing a semantic correspondence prior from modality $b$ to the spatial system of modality $a$.

To preserve original structural cues and avoid absorbing semantic changes into alignment, we inject the correspondence prior through residual contextualization:
\begin{equation}
\widetilde{\mathbf{F}}_a
=
\mathbf{F}_a + \mathbf{C}_{b\rightarrow a},
\quad
(a,b)\in\{(x,y),(y,x)\}.
\end{equation}
MFM then estimates reciprocal flow fields with lightweight convolutional heads:
\begin{equation}
\begin{aligned}
\mathcal{V}_{b\rightarrow a}
=
\mathcal{F}_{\omega_{b\rightarrow a}}
\left(
[\widetilde{\mathbf{F}}_b,\mathbf{F}_a]
\right),
\\
(a,b)\in\{(x,y),(y,x)\},
\end{aligned}
\end{equation}
where $\mathcal{F}_{\omega_{b\rightarrow a}}$ contains two $3\times3$ Conv-ReLU layers followed by a $1\times1$ convolution that regresses a two-channel displacement field $\mathcal{V}_{b\rightarrow a}\in\mathbb{R}^{2\times h\times w}$. Finally, differentiable bilinear warping $\mathcal{W}(\cdot,\cdot)$ generates aligned features:
\begin{equation}
\mathbf{F}_{b\rightarrow a}^{m}
=
\mathcal{W}
\left(
\widetilde{\mathbf{F}}_b,
\mathcal{V}_{b\rightarrow a}
\right),
\quad
(a,b)\in\{(x,y),(y,x)\}.
\end{equation}
Thus, $\mathbf{F}_{y\rightarrow x}^{m}$ aligns modality $y$ to the spatial system of modality $x$, and $\mathbf{F}_{x\rightarrow y}^{m}$ performs the reciprocal transformation. By conducting flow matching in the representation space, MFM provides symmetric geometric reasoning, mitigates single-anchor bias, and suppresses misregistration-induced pseudo-changes.

\begin{table*}[t]
\centering
\small
\setlength{\tabcolsep}{3pt}
\renewcommand{\arraystretch}{0.95}
\begin{tabular}{l|cccc|cccc|cccc|cccc}
\toprule
\multirow{2}{*}{\textbf{Methods}} 
& \multicolumn{4}{c|}{\textbf{HT-Wuhan}} 
& \multicolumn{4}{c|}{\textbf{HTCD}} 
& \multicolumn{4}{c|}{\textbf{Hi-BCD}} 
& \multicolumn{4}{c}{\textbf{BRIGHT}} \\
\cmidrule(lr){2-5} \cmidrule(lr){6-9} \cmidrule(lr){10-13} \cmidrule(lr){14-17}
& $F_1$ & Rec & Pre & IoU 
& $F_1$ & Rec & Pre & IoU 
& $F_{1}^{\mathrm{dem}}$ & $F_{1}^{\mathrm{new}}$ & mIoU & $\mathrm{m}F_1$ 
& $\mathrm{IoU}_{\mathrm{int}}$ & $\mathrm{IoU}_{\mathrm{dam}}$ & $\mathrm{IoU}_{\mathrm{des}}$ & $\mathrm{m}F_1$ \\
\midrule

\multicolumn{17}{l}{\textit{Task-specific CD architectures}} \\
\midrule

SUNet 
& 41.67 & 35.68 & 50.08 & 26.32 
& 80.92 & 79.25 & 82.66 & 67.96 
& 65.59 & 49.53 & 56.22 & 69.38 
& 56.57 & 14.09 & 33.92 & 61.09 \\

BiT 
& 45.48 & \underline{50.86} & 41.13 & 29.43 
& 86.72 & 83.10 & 90.67 & 76.56 
& 69.47 & 54.06 & 59.50 & 72.42 
& 61.54 & 17.36 & 38.23 & 64.51 \\

MSCDNet 
& 42.28 & 33.64 & 56.90 & 26.81 
& 88.36 & 86.71 & 90.08 & 79.15 
& 73.10 & 60.59 & 62.97 & 75.74 
& 66.32 & 11.17 & 45.37 & 64.90 \\

ChangeMamba 
& \underline{50.87} & \textbf{52.12} & 49.68 & \underline{34.11} 
& \underline{90.97} & 87.99 & \underline{94.15} & \underline{83.43} 
& 68.87 & 56.95 & 60.01 & 73.08 
& \underline{69.04} & \underline{22.51} & 43.70 & \underline{69.18} \\

HFA-PANet 
& 49.19 & 43.88 & 55.98 & 32.62 
& 90.16 & \underline{88.86} & 91.51 & 82.09 
& \underline{79.06} & \underline{65.98} & \underline{68.31} & \underline{79.99} 
& 65.08 & 16.59 & 31.45 & 63.09 \\

CD-Mask 
& 43.61 & 35.19 & 57.33 & 27.88 
& 85.15 & 78.42 & 93.14 & 74.14 
& 71.22 & 53.81 & 60.23 & 72.99 
& 61.90 & 6.29 & 41.89 & 61.05 \\

CD-Lamba  
& 46.72 & 38.04 & 60.51 & 30.48 
& 86.42 & 83.03 & 90.10 & 76.08 
& 73.12 & 61.21 & 63.58 & 76.17 
& 68.79 & 16.21 & 43.40 & 67.32 \\

BTC 
& 48.47 & 41.45 & 58.35 & 31.98 
& 88.57 & 85.32 & 92.08 & 79.49 
& 74.27 & 64.40 & 65.48 & 77.78
& 65.95 & 17.01 & \underline{48.48} & 67.73 \\

\midrule
\multicolumn{17}{l}{\textit{VFM-based adaptation methods}} \\
\midrule

Adapter-CD 
& 46.18 & 40.86 & 53.07 & 30.02 
& 83.45 & 78.31 & 89.30 & 71.60 
& 37.24 & 14.19 & 32.76 & 44.07 
& 68.93 & 19.21 & 45.90 & 68.50 \\

SAM-CD 
& 40.27 & 45.04 & 36.42 & 25.21 
& 57.61 & 68.19 & 49.87 & 40.46 
& 31.51 & 10.66 & 22.26 & 33.92 
& 58.89 & 2.74 & 21.64 & 52.87 \\

EFI-SAM 
& 41.15 & 33.01 & 54.64 & 25.91 
& 82.88 & 77.92 & 88.53 & 70.77 
& 33.85 & 18.29 & 23.28 & 36.23 
& 47.50 & 2.68 & 20.53 & 49.89 \\

PeftCD 
& 48.91 & 40.40 & \underline{61.96} & 32.37 
& 89.51 & 84.96 & \textbf{94.57} & 81.01 
& 37.21 & 7.39 & 23.83 & 35.49 
& 66.16 & 21.47 & 43.84 & 68.28 \\

ChangeDino 
& 32.55 & 46.66 & 24.99 & 19.44 
& 86.06 & 82.48 & 89.97 & 75.54 
& 32.30 & 4.17 & 21.49 & 32.23 
& 36.81 & 5.16 & 29.63 & 51.01 \\

SA-CDNet  
& 49.38 & 37.22 & \textbf{73.37} & 32.78 
& 74.68 & 69.53 & 80.67 & 59.59
& 70.43 & 59.89 & 61.79 & 74.69
& 68.59 & 8.16 & \textbf{49.23} & 64.94 \\

\midrule

\textbf{CoReFlow} 
& \textbf{52.95} & 47.34 & 60.07 & \textbf{36.01} 
& \textbf{91.53} & \textbf{89.15} & 94.04 & \textbf{84.39} 
& \textbf{80.50} & \textbf{66.79} & \textbf{69.39} & \textbf{80.83} 
& \textbf{71.58} & \textbf{26.44} & 38.62 & \textbf{69.67} \\

\bottomrule
\end{tabular}
\caption{Quantitative accuracy (\%) evaluation of the proposed CoReFlow and state-of-the-art methods on four benchmark datasets. The best and second-best results are highlighted in \textbf{bold} and \underline{underlined}. Note: dem, new, int, dam, and des denote demolished, newly-built, intact, damaged, and destroyed categories, respectively.}
\label{tab:comparison}
\end{table*}

\subsection{Similarity-Guided Token Exchange}
\label{sec:sgte}

Complementary to MFM's spatial calibration, intrinsic modality gaps still require semantic regularization. We introduce SGTE, as shown in Fig.~\ref{fig:3}(c), as a parameter-free constructor of semantic-preserving, modality-perturbed proxies. Highly similar regions across heterogeneous observations often share stable land-cover semantics; exchanging them synthesizes challenging positive feature pairs that perturb modality-specific styles without corrupting raw image statistics.

Given latent representations $\mathbf{F}_x$ and $\mathbf{F}_y$, we compute a dense cosine similarity map~\cite{radford2021learning}. To preserve structural integrity in remote sensing scenes, the map is partitioned into non-overlapping patches, and the top-$k$ most similar patches determine a binary exchange mask:
\begin{equation}
\mathbf{M}
=
\mathrm{Up}
\left(
\mathrm{TopK}
\left(
\mathrm{Pool}_{p}
\left(
\operatorname{sim}(\mathbf{F}_x,\mathbf{F}_y)
\right),
\lceil r|\mathcal{P}|\rceil
\right)
\right),
\end{equation}
where $\mathcal{P}$ is the patch set, $p$ is the patch size, $r$ defines the exchange ratio, and $\mathrm{Up}(\cdot)$ restores the original feature resolution. The exchanged features are derived as:
\begin{equation}
\begin{aligned}
\mathbf{F}_x^e
&=
\mathbf{M}\odot\mathbf{F}_y
+
(1-\mathbf{M})\odot\mathbf{F}_x, \\
\mathbf{F}_y^e
&=
\mathbf{M}\odot\mathbf{F}_x
+
(1-\mathbf{M})\odot\mathbf{F}_y .
\end{aligned}
\end{equation}
By injecting stylistically perturbed but semantically reliable patches, SGTE discourages the encoder from overfitting to domain-specific appearances and promotes common-feature learning. As a training-only regularizer, it is detached during inference and introduces no additional model complexity or memory overhead.

\subsection{Change Prediction and Optimization}
\label{sec:prediction}

Empowered by CFRL, CoReFlow predicts changes by jointly evaluating raw and geometrically calibrated feature discrepancies. The raw feature difference preserves direct evidence of semantic changes, while MFM-aligned differences compensate for spatial offsets and suppress misregistration-induced pseudo-changes. Retaining the raw difference also prevents MFM from over-correcting truly changed regions where reliable cross-modal correspondence may be absent. We thus aggregate three complementary difference maps:
\begin{equation}
\begin{aligned}
\Delta
=
\operatorname{Concat}\Big(
&|\mathbf{F}_x-\mathbf{F}_y|,\;
|\mathbf{F}_x-\mathbf{F}_{y\rightarrow x}^{m}|, \\
&|\mathbf{F}_y-\mathbf{F}_{x\rightarrow y}^{m}|
\Big),
\end{aligned}
\end{equation}
where $|\cdot|$ denotes the element-wise absolute difference. Here, MFM serves as a corrective alignment path rather than a replacement for direct comparison. SGTE-exchanged features are excluded from prediction because they are training-time perturbation proxies, keeping inference free from artificial feature discontinuities.

The discrepancy representation $\Delta$ is decoded by an FPNHead~\cite{lin2017feature}, denoted as $\mathcal{H}_{dec}$, to generate the final $N$-category prediction mask:
\begin{equation}
\mathbf{M}
=
\mathcal{H}_{dec}(\Delta),
\quad
\mathbf{M}\in\mathbb{R}^{N\times H\times W}.
\end{equation}

The overall training objective fuses standard task supervision with the CFRL penalty:
\begin{equation}
\mathcal{L}_{\mathrm{total}}
=
\mathcal{L}_{ce}
+
\mathcal{L}_{dice}
+
\lambda \mathcal{L}_{\mathrm{CFRL}},
\end{equation}
where $\lambda$ modulates the regularization strength. CFRL acts only as a training-time regularizer: the generators and SGTE are detached during inference, providing robust heterogeneous representations without reconstruction overhead.

\begin{figure}[t]
  \centering
  \includegraphics[width=0.95\linewidth]{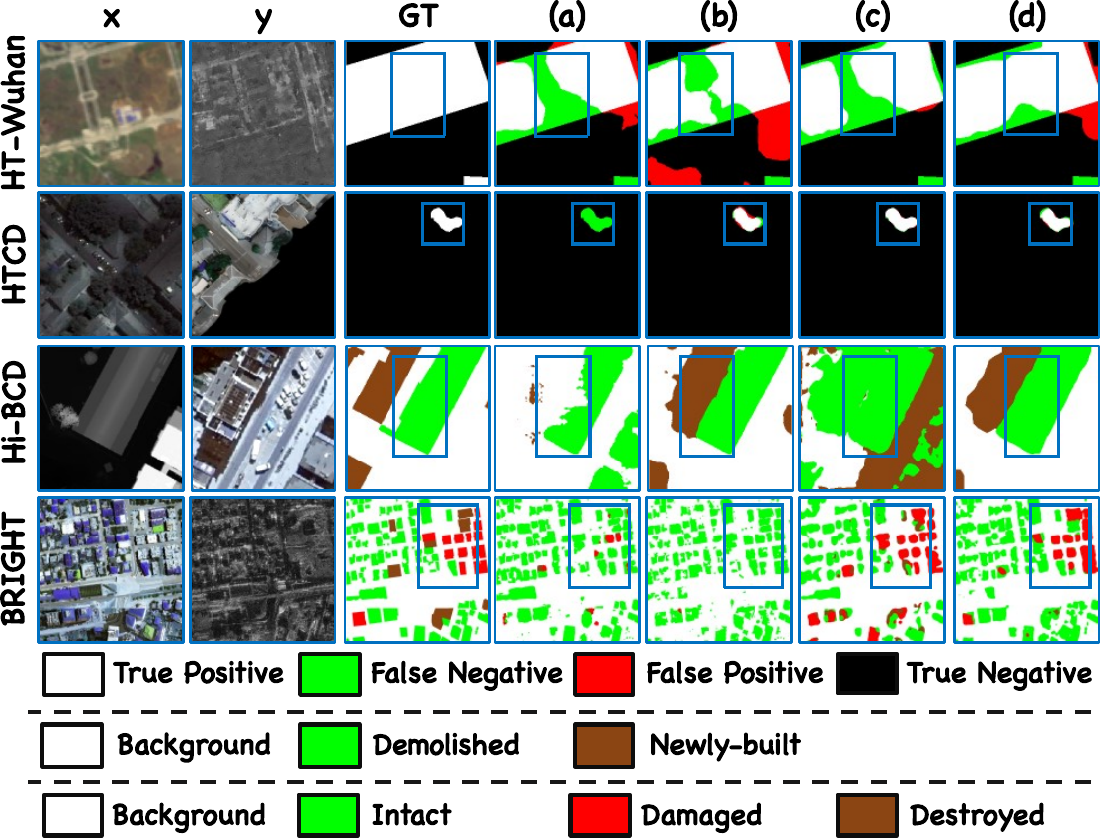}
  \caption{Qualitative comparison of change detection results on benchmark datasets. (a) ChangeMamba~\cite{chen2024changemamba}, (b) HFA-PANet~\cite{liu2025hierarchical}, (c) PeftCD~\cite{dong2025peftcd}, and (d) our proposed CoReFlow. GT is short for Ground Truth. x and y denote pre/post-event images.}
  \label{fig:4}
\end{figure}

% =========================================================
\section{Experiments and Results}
\label{sec:experiments}

\subsection{Experimental Setup}
All experiments are implemented in PyTorch on a single NVIDIA A800 GPU. We adopt DINOv3-B as the default frozen VFM backbone with latent dimension $d=256$. For PEFT, LoRA adapters with rank $r=8$ are inserted into the \texttt{qkv} and \texttt{proj} layers, with 0.05 dropout and no bias adaptation. The SGTE patch size and exchange ratio are set to $p=2$ and $r=0.1$, and the CFRL weight is $\lambda=0.1$. We train with batch size 8 using AdamW, an initial learning rate of $1\times10^{-4}$, weight decay of $5\times10^{-4}$, and PolyLR decay with power 0.9. All models are trained for 80k iterations. For fairness, DINO-based methods use DINOv3-B, while other baselines adopt comparable-capacity backbones.

\begin{figure}[t]
  \centering
  \includegraphics[width=\linewidth]{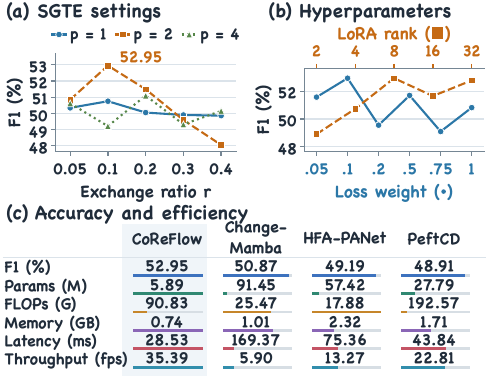}
  \caption{CoReFlow sensitivity to (a) SGTE patch size $p$ and exchange ratio $r$ and (b) LoRA rank and CFRL loss weight; (c) efficiency on $1 \times 3 \times 256 \times 256$ inputs. Bars show performance relative to the best value per metric.}
  \label{fig:sgte}
\end{figure}

\subsection{Datasets}

We evaluate our method on four heterogeneous remote sensing benchmarks covering three tasks: Binary Change Detection (BCD; optical-SAR HT-Wuhan~\cite{zhang2022domain} and satellite-drone HTCD~\cite{rs13183750}), Semantic Change Detection (SCD; DSM-optical Hi-BCD~\cite{LIU2024102358}), and Building Damage Assessment (BDA; optical-SAR BRIGHT~\cite{chen2025brightgloballydistributedmultimodal}).

\subsection{Evaluation Metrics}
\label{sec:metrics}

We adopt task-specific evaluation protocols. For BCD, we report IoU, Precision (Pre), Recall (Rec), and $F_1$-score on the changed class to evaluate temporal transition detection. For SCD and BDA, we report mean IoU (mIoU) and mean $F_1$-score (mF1) for overall multi-class performance, and also include changed-category IoU for detailed comparison.

\subsection{Comparative Studies}

We compare CoReFlow with representative SOTA methods, including task-specific CD architectures (SUNet~\cite{rs13183750}, BiT~\cite{chen2021remote}, MSCDNet~\cite{zhang2022domain}, ChangeMamba~\cite{chen2024changemamba}, HFA-PANet~\cite{liu2025hierarchical}, BTC~\cite{rolih2025change}, CD-Mask~\cite{ma2026cdmask}, and CD-Lamba~\cite{wu2026cd}) and recent VFM-based adaptation methods (Adapter-CD~\cite{zhao2023adapting}, SAM-CD~\cite{ding2024adapting}, EFI-SAM~\cite{huang2025sam}, PeftCD~\cite{dong2025peftcd}, ChangeDINO~\cite{cheng2025changedino}, and SA-CDNet~\cite{gan2025detect}). For fair comparison, DINO-based methods use DINOv3-Base, while the others adopt backbones with comparable capacity. Quantitative and qualitative results are reported in Tab.~\ref{tab:comparison} and Fig.~\ref{fig:4}.

% , and qualitative comparisons are shown in Fig.~\ref{fig:4}.

CoReFlow achieves the best overall performance across the four benchmarks. On HT-Wuhan and HTCD, it obtains 52.95\% $F_1$ and 84.39\% IoU, outperforming the strongest competitors by 2.08\% and 0.96\%, respectively. Under more severe heterogeneous settings, CoReFlow also reaches 80.83\% mF1 on Hi-BCD and 69.67\% mF1 on BRIGHT, surpassing strong task-specific and VFM-based baselines. Notably, PeftCD performs competitively on HTCD but drops sharply on Hi-BCD, indicating that simple PEFT is insufficient when modality gaps and spatial mismatch become more complex. In contrast, CoReFlow remains robust by jointly modeling common-feature representation and bidirectional geometric alignment.

\begin{table}[t]
\centering
\small
\setlength{\tabcolsep}{3.5pt}
\renewcommand{\arraystretch}{0.95}
\begin{tabular}{l|cc|cc}
\toprule
\multirow{2}{*}{\textbf{Backbone}} 
& \multicolumn{2}{c|}{\textbf{Baseline+MFM}} 
& \multicolumn{2}{c}{\textbf{CoReFlow} (Ours)} \\
\cmidrule(lr){2-3} \cmidrule(lr){4-5}
& $F_1$ & IoU & $F_1$ & IoU \\
\midrule

ViT-B 
& \underline{50.73} & \underline{33.98} 
& 51.77 (+1.04) & 34.93 (+0.95) \\

CLIP-ViT-B 
& 47.19 & 30.88 
& 48.43 (+1.24) & 31.96 (+1.08) \\

SAM2-B 
& 41.88 & 26.49 
& 45.02 (+3.14) & 29.13 (+2.64) \\

DINOv3-S 
& 47.37 & 31.03 
& 48.64 (+1.27) & 32.14 (+1.11) \\

DINOv3-S+ 
& 45.16 & 29.16 
& 46.09 (+0.93) & 29.95 (+0.79) \\

DINOv3-B 
& 48.73 & 32.22 
& \underline{52.95} (+4.22) & \underline{36.01} (+3.79) \\

DINOv3-L 
& \textbf{51.03} & \textbf{34.26} 
& \textbf{53.19} (+2.16) & \textbf{36.23} (+1.97) \\
\bottomrule
\end{tabular}
\caption{Backbone versatility evaluation on HT-Wuhan. The best and second-best results in each column are highlighted in \textbf{bold} and \underline{underlined}, respectively.}
\label{tab:backbone}
\end{table}
\subsection{Ablation Studies}

We conduct ablation studies on HT-Wuhan to validate backbone versatility, hyperparameter sensitivity, key components, and robustness. Results are summarized in Tabs.~\ref{tab:backbone}--Tab.~\ref{table:degraded} and Fig.~\ref{fig:sgte}. Extreme misalignment may lead to unreliable cross-modal
correspondences and localized prediction errors.

\noindent\textbf{Backbone versatility and sensitivity.}
Tab.~\ref{tab:backbone} shows that the proposed CFRL strategy consistently improves different VFMs and vision backbones, including ViT-B~\cite{dosovitskiy2020image}, CLIP-ViT-B~\cite{radford2021learning}, SAM2-B~\cite{ravi2024sam2}, and DINOv3~\cite{simeoni2025dinov3} variants. Compared with Baseline+MFM, the joint integration of
CFRL and SGTE improves DINOv3-B from 48.73\% to
52.95\% in $F_1$, with their individual contributions
quantified in Tab.~\ref{tab:ablation_modules_mfm}. These results demonstrate the
backbone versatility of our framework. Fig.~\ref{fig:sgte}(a,b) further analyzes key hyperparameters, from which we select $p=2$, $r=0.1$, LoRA rank 8, and CFRL weight $\lambda=0.1$ as the default configuration.

\begin{figure}[t]
  \centering
  \includegraphics[width=\linewidth]{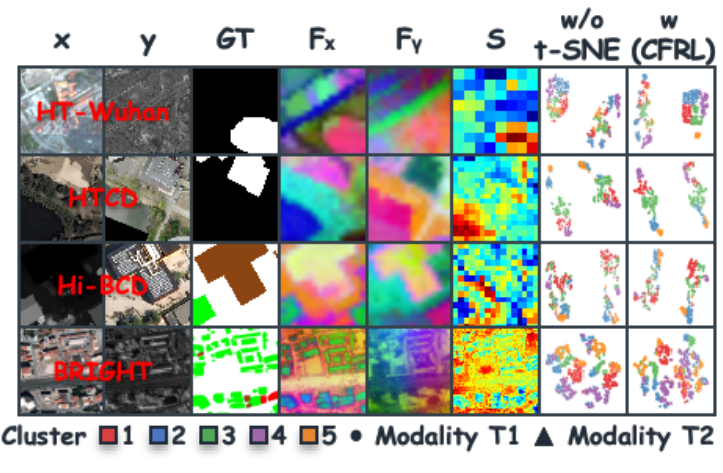}
  \caption{Learned representations across four benchmarks. $\mathbf{F}_x$ and $\mathbf{F}_y$ are modality feature maps; $\mathbf{S}$ is their similarity map. The t-SNE columns compare results with and without CFRL.}
  \label{fig:tsne}
\end{figure}

To assess CFRL's effect on the representation space, Fig.~\ref{fig:tsne} visualizes latent features and t-SNE embeddings across four benchmarks. Clusters 1--5 are obtained by applying $k$-means ($k=5$) to the latent feature tokens. Despite large appearance gaps, $\mathbf{F}_x$ and $\mathbf{F}_y$ exhibit consistent semantic responses, while $\mathbf{S}$ highlights reliable cross-modal correspondences. Compared with Baseline+MFM, CoReFlow yields more compact
clusters and stronger cross-modal mixing, reducing the unchanged-region latent distance from 1.1 to 0.99 (11\%).

\begin{table}[t]
\centering
\small
\setlength{\tabcolsep}{2.5pt}
\renewcommand{\arraystretch}{0.95}
\begin{tabular}{c|ccc|c|cc}
\toprule
\textbf{Setting} 
& \textbf{CFRL} 
& \textbf{MFM} 
& \textbf{SGTE} 
& \textbf{Direction} 
& $F_1$ 
& IoU \\
\midrule

\multicolumn{7}{c}{\textit{Key component ablation}} \\
\midrule

Baseline 
& \xmark & \xmark & \xmark 
& -- 
& 47.37 & 31.03 \\

+CFRL 
& \cmark & \xmark & \xmark 
& -- 
& 49.62 & 33.02 \\

+MFM 
& \xmark & \cmark & \xmark 
& Mutual 
& 48.73 & 32.22 \\

+CFRL+MFM 
& \cmark & \cmark & \xmark 
& Mutual 
& 51.28 & 34.48 \\

+CFRL+SGTE 
& \cmark & \xmark & \cmark 
& -- 
& 50.96 & 34.19 \\

\midrule
\multicolumn{7}{c}{\textit{MFM directional ablation with CFRL and SGTE}} \\
\midrule

Uni-flow 
& \cmark & \cmark & \cmark 
& $T_1 \rightarrow T_2$ 
& 50.51 & 33.78 \\

Uni-flow 
& \cmark & \cmark & \cmark 
& $T_2 \rightarrow T_1$ 
& 52.31 & 35.42 \\

\midrule

CoReFlow 
& \cmark & \cmark & \cmark 
& Mutual
& \textbf{52.95} 
& \textbf{36.01} \\

\bottomrule
\end{tabular}
\caption{Ablation study of key components and MFM flow directions on HT-Wuhan. Best results are in \textbf{bold}.}
\label{tab:ablation_modules_mfm}
\end{table}

\begin{table}[t]
\centering
\small
\setlength{\tabcolsep}{2.5pt}
\renewcommand{\arraystretch}{0.95}
\begin{tabular}{c|cccc}
\toprule
\multirow{2}{*}{\textbf{Methods}} 
& \textbf{HT-Wuhan} 
& \textbf{HTCD} 
& \textbf{Hi-BCD} 
& \textbf{BRIGHT} \\
& $\Delta F_1 \downarrow$ 
& $\Delta F_1 \downarrow$ 
& $\Delta \mathrm{m}F_1 \downarrow$ 
& $\Delta \mathrm{m}F_1 \downarrow$ \\
\midrule

ChangeMamba 
& 3.70 
& 9.13 
& 4.12 
& 3.76 \\

HFA-PANet 
& \underline{3.66} 
& \underline{7.87} 
& \underline{4.11} 
& 3.89 \\

PeftCD 
& 4.04 
& 10.29 
& 5.40 
& \underline{3.73} \\

\midrule

\textbf{CoReFlow} 
& \textbf{3.48} 
& \textbf{7.05} 
& \textbf{3.50} 
& \textbf{3.46} \\

\bottomrule
\end{tabular}
\caption{Quantitative evaluation (\%) of performance degradation under spatial misalignment. The best and second-best results are highlighted in \textbf{bold} and \underline{underlined}.}
\label{table:degraded}
\end{table}

\noindent\textbf{Component and direction ablation.}
Tab.~\ref{tab:ablation_modules_mfm} validates the effectiveness of CFRL, MFM, and SGTE. CFRL improves the baseline $F_1$ from 47.37\% to 49.62\%, and combining CFRL with MFM further raises it to 51.28\%, confirming the complementarity between common-feature learning and spatial alignment. The full CoReFlow achieves the best $F_1$ of 52.95\%. Moreover, the directional ablation shows that unidirectional flow is sensitive to the chosen temporal anchor, while mutual flow performs best, indicating that bidirectional alignment alleviates the reference bias caused by treating $T_1$ as a fixed prior.

\noindent\textbf{Robustness to misalignment.}
We further assess robustness under spatial perturbations using unaligned test sets in Tab.~\ref{table:degraded}. CoReFlow consistently shows the smallest degradation in the main F-score metrics across all four benchmarks. For example, on HTCD, its $F_1$ drops by only 7.05\%, compared with 7.87\%--10.29\% for competing methods. We apply identical synthetic perturbations across methods
to 30\% of test pairs at three severity levels, combining
translations ($\sim$15/20/25 pixels), rotations
($\sim$5/10/15$^\circ$), and dataset-specific shear. MFM reduces the end-point error (EPE) against known affine offsets from 2.6 to 1.7 latent pixels (36\%), supporting its geometric correction capability.

\subsection{Efficiency and Complexity Analysis}

Fig.~\ref{fig:sgte}(c) compares the accuracy--efficiency trade-off between CoReFlow and representative baselines. CoReFlow achieves the best $F_1$ with 5.89M trainable
parameters, including 2.07M training-only generator parameters, and a peak inference memory of 0.74 GiB. Training requires 8.30 GiB and 0.45 s/iter, compared with 16.32 GiB and 0.59 s/iter for ChangeMamba.
Both generators and SGTE are discarded at inference, introducing no additional inference overhead. Meanwhile, CoReFlow maintains competitive latency and throughput, demonstrating a favorable balance between robustness and efficiency.

\section{Conclusion}
\label{sec:conclusion}

In this paper, we presented CoReFlow, a unified framework for MCD that couples common-feature representation learning with bidirectional latent flow matching. Its core CFRL paradigm employs dual modality-specific decoders and a reconstruction--re-encoding loop to encourage frozen VFMs to learn modality-invariant yet change-discriminative representations, while MFM and parameter-free SGTE mitigate spatial misregistration and modality-induced pseudo-changes. Experiments across binary, semantic, and damage-level tasks demonstrate consistent state-of-the-art performance and strong robustness. Since the generators and SGTE are removed at inference, CoReFlow retains a compact footprint and low memory consumption. 

\section*{Acknowledgments}
This work was supported by the National Natural Science
Foundation of China under Grant No.~42671469.

\bibliography{refs}
\end{document}